\documentclass[preprint,review,10pt]{elsarticle}

\newlength{\savedtextwidth}
\usepackage[
    a4paper,
    top=43mm,
    bottom=43mm,
    left=48mm,
    right=48mm,
    footskip=10mm
]{geometry}

\usepackage{newtxtext}

\usepackage{setspace}
\AtBeginDocument{\doublespacing}

\usepackage{adjustbox}
\usepackage{booktabs}
\usepackage{graphicx}
\usepackage{placeins}

\usepackage{amsmath}
\usepackage{amssymb}
\usepackage{multirow}

\usepackage{microtype}
\usepackage{xurl}
\usepackage[hidelinks]{hyperref}


\journal{Pattern Recognition}

\begin{document}

\begin{frontmatter}


%% use the tnoteref command within \title for footnotes,
%% use the tnotetext command for theassociated footnote,
%% use the fnref command within \author or \affiliation for footnotes,
%% use the fntext command for theassociated footnote,
%% use the corref command within \author for corresponding author footnotes,
%% use the cortext command for theassociated footnote,

\title{RADNet: Retinex-based adaptive spatial diffusion network for thermal-guided low-light UAV image enhancement}

\author[aff1]{Yu Wang}
\ead{w125211068@stu.ahu.edu.cn}

\author[aff1,aff2,aff3]{Zhicheng Zhao}
\ead{zhaozhicheng@ahu.edu.cn}

\author[aff3,aff4]{Jiangong Xu\corref{cor1}}
\ead{dd_xjg@ahu.edu.cn}

\author[aff5,aff6]{Dong Geng}
\ead{513304723@qq.com}

\author[aff5,aff6]{Changyu Shi}
\ead{shichangyu@zju.edu.cn}

\author[aff1,aff2,aff3]{Chenglong Li}
\ead{lcl1314@foxmail.com}

\author[aff3,aff4]{Jin Tang}
\ead{tangjin@ahu.edu.cn}

\author[aff3,aff4]{Bin Luo}
\ead{luobin@ahu.edu.cn}

%% Corresponding author
\cortext[cor1]{Corresponding author: Jiangong Xu.}

%% Affiliations
\affiliation[aff1]{
  organization={School of Artificial Intelligence, Anhui University},
  city={Hefei},
  postcode={230601},
  country={China}
}

\affiliation[aff2]{
  organization={Key Laboratory of Intelligent Computing \& Signal Processing (Anhui University), Ministry of Education},
  city={Hefei},
  postcode={230601},
  country={China}
}

\affiliation[aff3]{
  organization={Anhui Provincial Key Laboratory of Multimodal Cognitive Computation},
  city={Hefei},
  postcode={230601},
  country={China}
}

\affiliation[aff4]{
  organization={School of Computer Science and Technology, Anhui University},
  city={Hefei},
  postcode={230601},
  country={China}
}

\affiliation[aff5]{
  organization={Anhui Jiaojian Traffic Development \& Research Center Co., Ltd.},
  city={Hefei},
  country={China}
}

\affiliation[aff6]{
  organization={Anhui Provincial Key Laboratory of Intelligent Detection and Diagnosis for Traffic Infrastructure},
  city={Hefei},
  country={China}
}

\begin{abstract}
Low-Light UAV imagery often suffers from severe underexposure and spatially nonuniform illumination, which obscure visible structures and degrade downstream perception. Thermal imagery can provide complementary structural cues under such conditions. However, modality-specific thermal responses and residual cross-modal misalignment may introduce boundaries that are unreliable for visible-image restoration. Although recent studies have explored adaptive thermal feature fusion and multimodal Retinex modeling, the spatial suitability of thermal structures for visible restoration and their subsequent use in illumination propagation remain insufficiently explored. To address this issue, we propose RADNet, a Retinex-based adaptive spatial diffusion network for thermal-guided low-light UAV image enhancement. Its Adaptive Guidance Extraction Module (AGEM) jointly assesses local visible structural-restoration demand, thermal spatial reliability, and cross-modal structural agreement, integrating these cues into a consensus guidance map through sparse feature selection, long-range context modeling, and reliability-aware gating. This map regulates thermal structural compensation and weights thermal boundary cues. The Retinex-Based Spatial Diffusion Module (RSDM) integrates spatially adaptive diffusion coefficients and consensus-weighted thermal boundary responses into deterministic illumination propagation to regulate illumination transitions across structural boundaries. The propagated illumination further guides RGB reconstruction through shared luminance adjustment across color channels, helping preserve inter-channel color consistency. Extensive experiments on DroneVehicle, KUST4K, and UWOT demonstrate the effectiveness of RADNet for low-light image enhancement, while additional downstream evaluations further validate the perceptual benefits of the enhanced images.
\end{abstract}

%% Keywords

\end{frontmatter}

\section{Introduction}
\label{sec:introduction}

Nighttime unmanned aerial vehicle (UAV) images often suffer from severe underexposure, sensor noise, color distortion, and spatially uneven illumination. In severely underexposed regions, weakened boundaries and textures make structural recovery essential for low-light image enhancement (LLIE)~\cite{guo2017lime,Retinexformer}. Effective enhancement must therefore adapt to local degradation, recovering poorly observed structures while preserving details in well-exposed regions.

Existing LLIE methods exploit Retinex priors~\cite{guo2017lime,land1971retinex,Chen2018Retinex,wu2022uretinex,fu2026stgv}, learned restoration~\cite{Retinexformer}, and generative priors~\cite{zhao2026retinexgdp}. These approaches improve illumination estimation and detail recovery but primarily depend on visible observations and learned image statistics. Under severe underexposure, insufficient scene-specific evidence leaves structural recovery ambiguous, motivating complementary measurements.

\begin{figure}[!htb]
\linespread{1}\selectfont
    \centering
    \includegraphics[width=\linewidth]{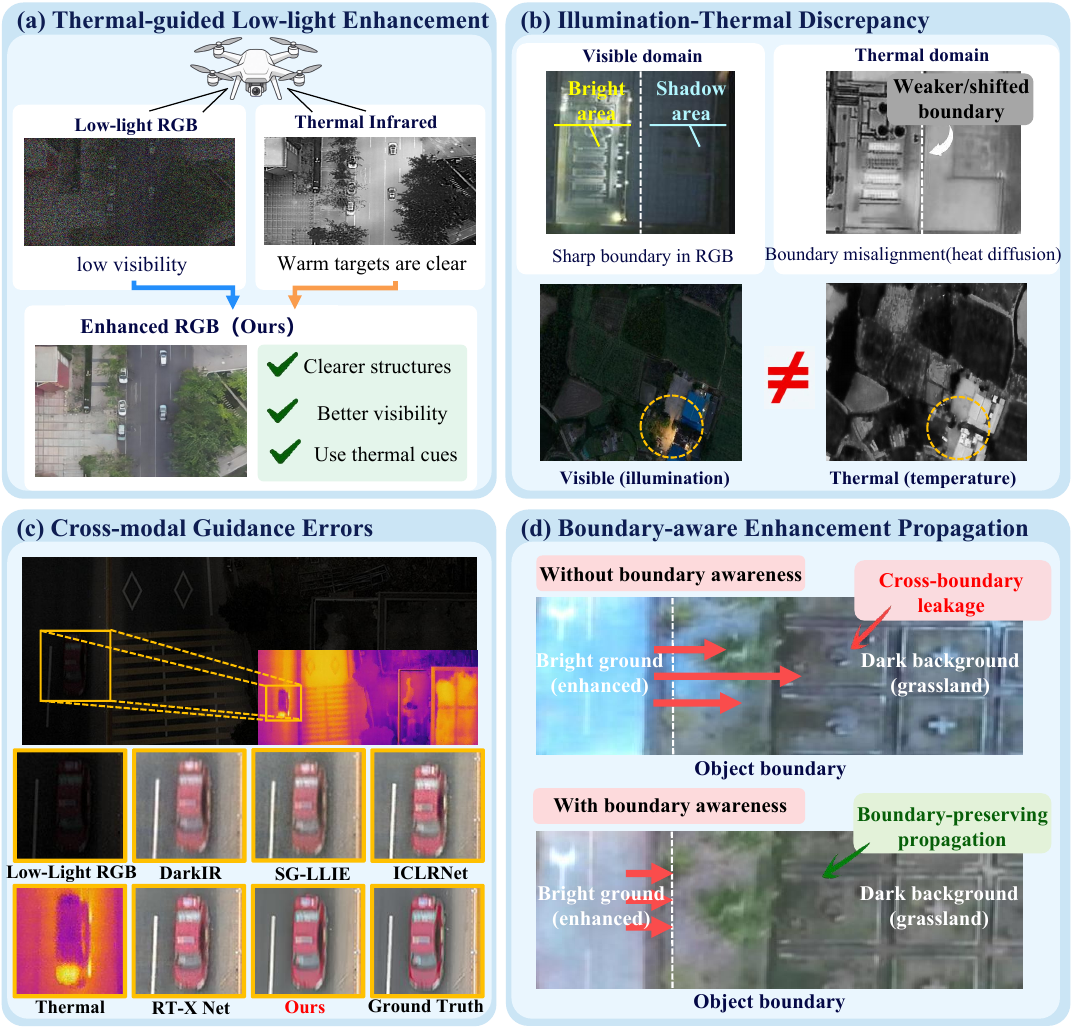}
    \caption{Motivation for RADNet. (a) Thermal observations provide complementary structural cues for restoring degraded visible images under low-light conditions. (b) Differences in imaging mechanisms and spatial misalignment lead to inconsistent boundaries between visible and thermal images, making direct thermal guidance unreliable. (c) Visual comparisons illustrate the challenges of local structure recovery and potential artifacts caused by unreliable structural guidance. (d) Boundary-aware illumination propagation leverages reliable structural constraints to suppress cross-boundary brightness leakage and preserve local structural consistency.}
    \label{fig:motivation}
\end{figure}

Thermal infrared imagery can provide complementary structural cues where visible observations are severely degraded (Fig.~\ref{fig:motivation}(a)), motivating thermal-guided enhancement methods~\cite{cao2023deep,wang2025thermal}. However, differences in imaging mechanisms, thermal diffusion, and residual misalignment can produce thermal boundaries inconsistent with visible appearance (Fig.~\ref{fig:motivation}(b)). Consequently, the availability of thermal observations alone does not guarantee useful structural guidance. Their contribution should depend on local restoration demand, thermal spatial reliability, and structural agreement with visible observations. While severely degraded regions may benefit from supplementary thermal structures, unreliable or inconsistent structural responses should be attenuated during explicit feature compensation, as illustrated by the cross-modal guidance errors in Fig.~\ref{fig:motivation}(c). This motivates selective thermal structural compensation rather than indiscriminate structural transfer.

Selecting suitable thermal structures, however, is only part of the restoration process. Their structural information must also be translated into appropriate constraints for illumination estimation. Retinex-based illumination estimation commonly uses structural priors to balance illumination smoothness and boundary preservation~\cite{guo2017lime,wu2022uretinex}, but visible cues can become unreliable under severe degradation. Inadequate boundary guidance can cause brightness leakage across distinct regions (Fig.~\ref{fig:motivation}(d)), while directly imposing thermal gradients risks introducing inconsistent structures. Therefore, thermal structural evidence needs to be selectively weighted and incorporated into illumination propagation, so that reliable boundaries constrain illumination transitions without allowing misleading responses to distort the estimated illumination.

To address these issues, we propose RADNet, a Retinex-based adaptive spatial diffusion network for thermal-guided low-light UAV image enhancement. Its Adaptive Guidance Extraction Module (AGEM) jointly assesses local visible structural-compensation demand, thermal spatial reliability, and cross-modal structural agreement to construct a shared consensus guidance map through sparse feature selection, long-range context modeling, and reliability-aware gating. This map selectively regulates thermal feature compensation and provides spatial weights for subsequent thermal boundary constraints. The Retinex-Based Spatial Diffusion Module (RSDM) uses this map to construct weighted thermal boundary responses and spatially adaptive diffusion coefficients. These cues guide each step of Iterative Illumination Propagation (IIP), which refines log-illumination using visible log-luminance as an anchor. The propagated illumination further guides RGB reconstruction through shared luminance adjustment across color channels, producing a color-preserving enhancement prior. By using the same consensus guidance for feature compensation and illumination propagation, RADNet connects cross-modal structural evidence selection with Retinex-based image reconstruction.

The main contributions are summarized as follows:

\begin{itemize}
\item We propose a Retinex-based adaptive spatial diffusion network (RADNet) for thermal-guided low-light UAV image enhancement. RADNet uses a shared structural guidance map to couple thermal feature compensation with illumination estimation.

\item We develop an Adaptive Guidance Extraction Module (AGEM) that jointly assesses local restoration demand in the visible image, the spatial reliability of thermal structures, and cross-modal structural agreement. The resulting guidance map selectively regulates thermal structural compensation.

\item We introduce a Retinex-Based Spatial Diffusion Module (RSDM) that integrates spatially adaptive diffusion coefficients and consensus-weighted thermal boundary cues into iterative illumination refinement. The refined illumination guides RGB reconstruction through a shared luminance gain across color channels.
\end{itemize}

\section{Related Work}
\label{sec:related_work}

\subsection{Single-Image Low-Light Enhancement}
\label{subsec:single_image_llie}

Single-image low-light image enhancement (LLIE) methods recover visibility through Retinex-inspired decomposition, which separates reflectance restoration from illumination adjustment~\cite{Chen2018Retinex}, and adaptive feature modeling. Reference-free curve estimation and self-calibrated illumination correction reduce dependence on paired training data~\cite{guo2020zerodce}. Signal-to-noise and illumination cues further guide spatially adaptive feature interactions~\cite{xu2022snr,Retinexformer}. Generative approaches further address restoration ambiguity through Retinex-based diffusion~\cite{yi2023diffretinex} and generative priors~\cite{zhao2026retinexgdp}. Despite improvements in restoration capacity and supervision flexibility, these methods remain dependent on visible measurements and learned image statistics. Under severe underexposure, missing scene-specific evidence limits the recovery of poorly observed boundaries, motivating complementary sensing modalities.

\subsection{Thermal and Generated Infrared Guidance}
\label{subsec:thermal_guided_llie}

Infrared-guided enhancement exploits measured thermal observations or infrared representations generated from visible images. Measured thermal imagery provides complementary structural evidence under insufficient illumination. Existing methods exploit this evidence through thermal-guided convolutions~\cite{cao2023deep}, multimodal Retinex restoration~\cite{wang2025thermal}, or cross-modal attention~\cite{jha2025rt}. RMGNet~\cite{UWOT} further addresses weak alignment through reliability-aware calibration and adaptive enhancement routing. However, spatial correspondence does not necessarily ensure structural compatibility, and RMGNet does not explicitly incorporate reliable thermal boundaries into illumination propagation.

Generated infrared guidance instead derives auxiliary representations from visible inputs using learned RGB-to-TIR translation models. These representations have been used to enhance Fourier-domain phase features for structural recovery~\cite{zhang2024dmfourllie} and to guide reflectance estimation in Retinex-based enhancement~\cite{zhang2025cmretinexnet}. Such representations do not provide independent thermal measurements. This distinction is essential when assessing guidance reliability: measured thermal cues require cross-modal compatibility assessment, while generated cues remain conditioned on the available visible evidence and learned priors.

\subsection{Structural Guidance and Retinex-Based Spatial Diffusion}
\label{subsec:structure_constrained_retinex}

Retinex decomposition separates reflectance and illumination but is underdetermined, requiring additional constraints~\cite{land1971retinex,wu2022uretinex}. Variational and Retinex-based methods incorporate structural regularization or noise modeling to stabilize estimation~\cite{fu2016srie,guo2017lime}. Sparse-gradient priors and learned structural guidance preserve meaningful boundaries~\cite{lolv2,xu2023smg}, while structure-guided variational and boundary-constrained models refine illumination estimation~\cite{fu2026stgv,li2026bcns}. Classical spatial diffusion regulates local information propagation through adaptive diffusion coefficients~\cite{perona1990scale}, while learned anisotropic diffusion incorporates external structural guidance into iterative spatial refinement~\cite{metzger2023guided}. Model-based propagation and trainable unfolding further integrate analytic priors with learned restoration operators~\cite{liu2022hybridpriors,liu2021ruas,wu2022uretinex}. However, modality-specific structural discrepancies may make direct thermal boundary guidance unreliable. How to transform suitable thermal structures into adaptive diffusion constraints for Retinex illumination refinement remains insufficiently explored.

% Methodology section for insertion into the manuscript.
% Required packages: amsmath, amssymb, graphicx.
% Uses the existing bibliography keys and Picture/framework.png.

\section{Methodology}
\label{sec:methodology}

\subsection{Overall framework}
\label{sec:method_overview}

\begin{figure}[!htbp]
\centering
\includegraphics[width=\linewidth]{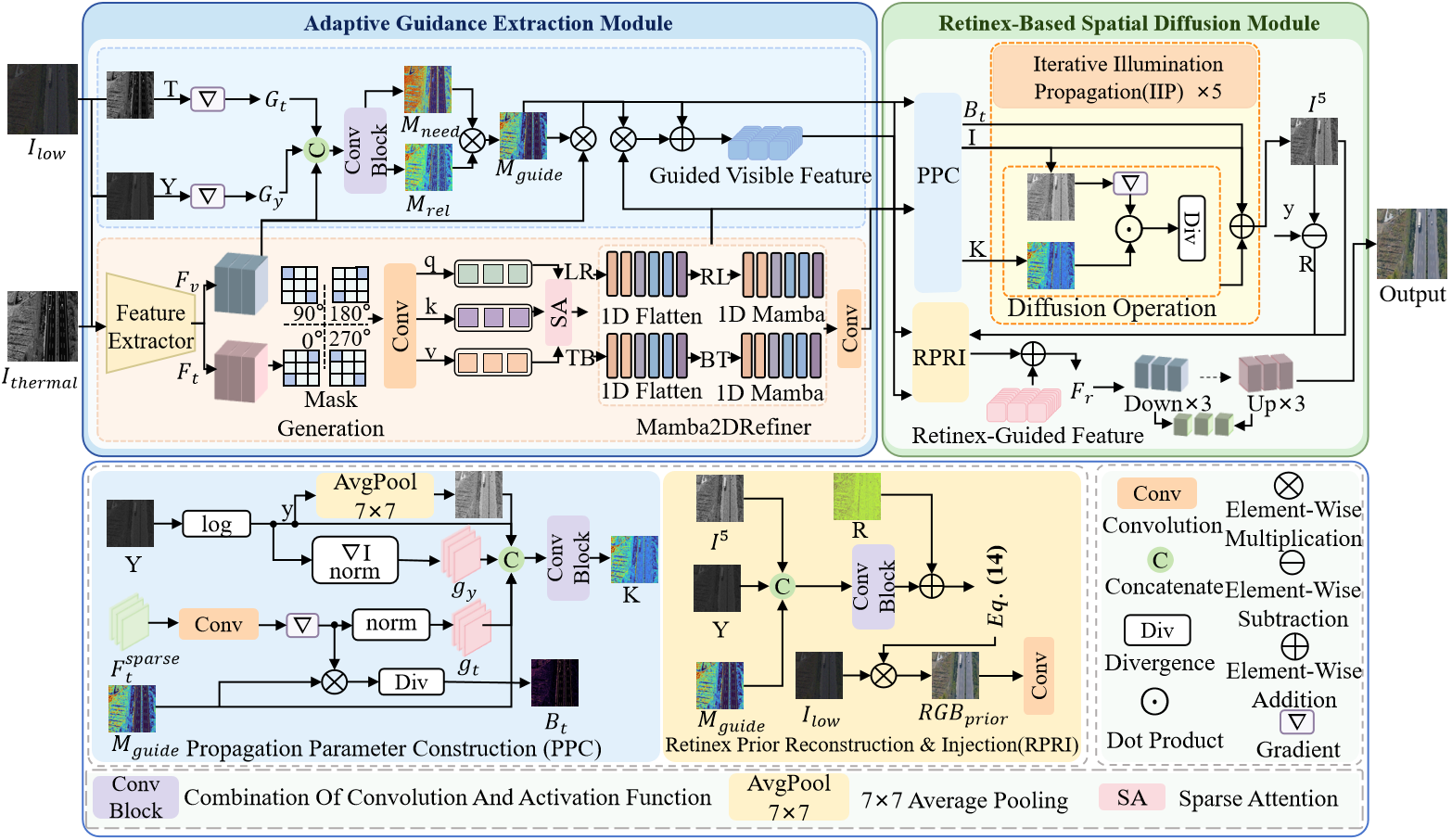}
\caption{RADNet architecture. AGEM selects thermal features and produces the guidance map \(M_{\mathrm{guide}}\). In RSDM, Propagation Parameter Construction (PPC) supplies the initial log-illumination, the diffusion coefficient \(K\), and the thermal boundary response \(B_t\). Iterative Illumination Propagation (IIP, upper right) refines the estimate over five steps. Retinex Prior Reconstruction and Injection (RPRI) uses the final estimate to construct an RGB prior and injects its projected features into the guided visible feature. The lower insets detail PPC and RPRI.}
\label{fig:framework}
\end{figure}

RADNet couples thermal feature compensation with illumination recovery through shared structural guidance. As illustrated in Fig.~\ref{fig:framework}, the Adaptive Guidance Extraction Module (AGEM) selects thermal structures and regulates their compensation according to visible restoration demand and cross-modal reliability. The Retinex-Based Spatial Diffusion Module (RSDM) uses this guidance to construct the propagation parameters. Iterative Illumination Propagation (IIP) refines the log-illumination estimate over five steps, and the final estimate guides the construction of an RGB prior.

Given a low-light image \(I_{\mathrm{low}}\in[0,1]^{H\times W\times3}\) and its thermal observation \(I_{\mathrm{thermal}}\in[0,1]^{H\times W\times1}\), separate \(3\times3\) convolutions extract the visible and thermal features \(F_v,F_t\in\mathbb R^{H\times W\times C}\), where \(C\) is the feature width. The luminance is \(Y=\mathcal Y(I_{\mathrm{low}})=0.299I_{\mathrm{low}}^r+0.587I_{\mathrm{low}}^g+0.114I_{\mathrm{low}}^b\), with superscripts \(r,g,b\) identifying RGB channels. Here, \(H,W\) are padded spatial dimensions divisible by eight, and \(H_0,W_0\) are the original dimensions. Omitting the batch dimension, the two modules operate as

\begin{equation}
\begin{aligned}
(F_v^g,F_t^{\mathrm{sparse}},M_{\mathrm{guide}})
    &=f_{\mathrm{AGEM}}(F_v,F_t,Y,I_{\mathrm{thermal}}),\\
(F_r,I_{\mathrm{prior}})
    &=f_{\mathrm{RSDM}}(I_{\mathrm{low}},F_v^g,F_t^{\mathrm{sparse}},M_{\mathrm{guide}}).
\end{aligned}
\label{eq:method_modules}
\end{equation}

Here, \(F_t^{\mathrm{sparse}}\) is the selected and refined thermal feature. The joint structural-guidance map \(M_{\mathrm{guide}}\in[0,1]^{H\times W\times1}\) weights thermal compensation in AGEM and regulates illumination propagation in RSDM. The compensated visible feature $F_v^g$ and the Retinex prior-augmented feature $F_r$ serve as intermediate representations for subsequent reconstruction. All feature outputs retain \(H\times W\times C\). While \(M_{\mathrm{guide}}\) explicitly regulates structural compensation and illumination guidance, the shallow thermal feature \(F_t\) is retained as an auxiliary reconstruction cue without explicit consensus weighting. Reconstruction fuses \(F_r\) with \(F_t\) to obtain \(F_f\) and predicts an RGB residual:

\begin{equation}
\begin{aligned}
F_f&=\phi_f([F_r,F_t]),\\
\widehat I&=\mathcal C_{[0,1]}\!\left(I_{\mathrm{low}}+f_{\mathrm{rec}}(F_f,F_t)\right).
\end{aligned}
\label{eq:method_output}
\end{equation}

The operator \(\phi_f\) is a \(1\times1\) convolution followed by LeakyReLU, and \(f_{\mathrm{rec}}\) is an encoder--decoder with three downsampling stages and three upsampling stages. Its decoder uses dilated depthwise convolutions and SimpleGate~\cite{chen2022nafnet}. The shallow thermal feature \(F_t\) provides auxiliary guidance through bounded spatial feature transformation~\cite{wang2018sft}. A bottleneck head provides the auxiliary RGB prediction \(\widehat I_s\in\mathbb R^{H/8\times W/8\times3}\). The enhanced output \(\widehat I\) is cropped to \(H_0\times W_0\). Throughout, \([\cdot]\), \(\odot\), \(\sigma\), and \(\mathcal C_{[a,b]}\) denote channel concatenation, elementwise multiplication with broadcasting, sigmoid, and clipping to \([a,b]\), respectively.

\subsection{Adaptive Guidance Extraction Module}
\label{sec:method_agem}

AGEM models restoration demand and structural suitability with the restoration-demand map \(M_{\mathrm{need}}\) and the cross-modal transfer-reliability map \(M_{\mathrm{rel}}\), respectively. A large \(M_{\mathrm{need}}\) indicates a greater need for supplementary visible structure, whereas a large \(M_{\mathrm{rel}}\) indicates that the selected thermal structure is estimated to be suitable for transfer. Both maps lie in \([0,1]^{H\times W\times1}\). Their product, \(M_{\mathrm{guide}}\), controls joint guidance: low reliability can suppress thermal compensation even where restoration demand is high.

\subsubsection{Restoration demand estimation}

For a scalar map \(X\), define its gradient magnitude and spatial normalization as

\begin{equation}
\begin{aligned}
\mathcal G(X)&=\sqrt{(\delta_x^+X)^2+(\delta_y^+X)^2+\varepsilon},\\
\mathcal N(G)&=\frac{G}{\operatorname{stopgrad}(\max_{h,w}G)+\varepsilon}.
\end{aligned}
\label{eq:method_gradients}
\end{equation}

The operators \(\delta_x^+,\delta_y^+\) are horizontal and vertical forward differences, set to zero at terminal boundaries. The constant \(\varepsilon=10^{-6}\) stabilizes computation. For a nonnegative magnitude map \(G\), \(\mathcal N\) normalizes by its per-image maximum over row and column indices \(h,w\), while \(\operatorname{stopgrad}\) prevents gradients through that maximum. With \(G_y=\mathcal G(Y)\) and \(G_t=\mathcal G(I_{\mathrm{thermal}})\), restoration demand is estimated as:

\begin{equation}
\begin{aligned}
M_{\mathrm{dark}}&=1-Y,\qquad M_{\mathrm{weak}}=\exp(-G_y),\\
D_g&=|\mathcal N(G_y)-\mathcal N(G_t)|,\\
M_{\mathrm{need}}&=\sigma\!\left(f_{\mathrm{need}}([F_v,F_t,M_{\mathrm{dark}},M_{\mathrm{weak}},D_g])\right).
\end{aligned}
\label{eq:method_demand}
\end{equation}

The darkness map \(M_{\mathrm{dark}}\) increases as luminance decreases, while \(M_{\mathrm{weak}}\) emphasizes weak visible gradients. The discrepancy map \(D_g\) can indicate missing visible details or modality inconsistency. The convolutional predictor \(f_{\mathrm{need}}\) interprets these cues jointly with \(F_v,F_t\) to estimate \(M_{\mathrm{need}}\).

\subsubsection{Thermal structure selection and refinement}

The Mask Generation block aggregates thermal context with a shared directional masked depthwise convolution applied at \(0^\circ,90^\circ,180^\circ,270^\circ\). The integer offset \(o\) sets the excluded near-center region: the \((2o+3)\times(2o+3)\) kernel uses positions above the center and to its left on the center row, excluding Manhattan distances no greater than \(o\). Inverse-rotated responses are concatenated and fused into the masked-context feature \(F_t^m\) without estimating displacement.

The Projection Layer forms the visible query \(Q_v\), thermal key \(K_t\), and thermal value \(V_t\). The \(1\times1\) projections \(\phi_q,\phi_k,\phi_v\) and gated refinement operators \(\mathcal A_q,\mathcal A_k,\mathcal A_v\) have independent parameters. For a feature map \(F\), the common refinement form is

\begin{equation}
\begin{aligned}
\mathcal A(F)&=F+\phi_p\!\left(\phi_{\mathrm{dw}}(F)\odot\sigma(\phi_g(F))\right),\\
Q_v&=\mathcal A_q(\phi_q(F_v)),\\
K_t&=\mathcal A_k(\phi_k(F_t^m)),\qquad
V_t=\mathcal A_v(\phi_v(F_t^m)).
\end{aligned}
\label{eq:method_qkv}
\end{equation}

Here, $\phi_{\mathrm{dw}}$ and $\phi_p$ are depthwise $3\times3$ and pointwise $1\times1$ convolutions, respectively, and $\phi_g$ is a two-layer pointwise gate predictor with GELU. Sparse Attention (SA) compares projected features within non-overlapping \(w\times w\) windows:

\begin{equation}
\begin{aligned}
C_s&=\Gamma\overline Q_v\overline K_t^{\mathsf T},\\
A_s&=\operatorname{softmax}_{\mathrm{key}}(\mathcal T_\rho(C_s)),\qquad
F_t^{\mathrm{attn}}=\phi_o(A_sV_t).
\end{aligned}
\label{eq:method_sparse}
\end{equation}

After window and head reshaping, the same symbols denote \(Q_v,K_t,V_t\in\mathbb R^{N_w\times d_h}\), with indices omitted, \(N_w=w^2\), \(d_h=C/n_h\), and \(n_h\) attention heads. The similarity matrix \(C_s\) and attention-weight matrix \(A_s\), both of size \(N_w\times N_w\), associate visible queries with thermal candidates. Overbars denote channel-wise \(\ell_2\) normalization per token, \(\mathsf T\) denotes transpose, and \(\Gamma\) is a learned per-head scale. For retained fraction \(\rho\), \(\mathcal T_\rho\) keeps the \(k=\max\{1,\min(N_w,\lfloor\rho N_w\rfloor)\}\) largest scores per query and sets the rest to \(-10^4\). Softmax normalizes over thermal keys. Head concatenation and spatial reassembly precede the \(1\times1\) projection \(\phi_o\), yielding the aggregated thermal feature \(F_t^{\mathrm{attn}}\).

To exchange information beyond individual windows, Mamba2DRefiner applies a shared Mamba operator~\cite{gu2024mamba} to four spatial sequences:

\begin{equation}
\begin{aligned}
Z&=\phi_{\mathrm{pre}}(F_t^{\mathrm{attn}})
  +\phi_{\mathrm{local}}(\phi_{\mathrm{pre}}(F_t^{\mathrm{attn}})),\\
U_d&=\mathcal S_d^{-1}\!\left(
\operatorname{Mamba}(\operatorname{LN}(\mathcal S_d(Z)))\right),\\
F_t^{\mathrm{sparse}}&=F_t^{\mathrm{attn}}
+\tanh(\gamma_m)\phi_m\!\left(\frac14\sum_{d=1}^{4}U_d\right).
\end{aligned}
\label{eq:method_mamba}
\end{equation}

Here, \(Z\) is the locally enriched feature, and \(U_d\) is the spatially restored output for scan direction \(d\in\{1,2,3,4\}\). The pointwise projections \(\phi_{\mathrm{pre}},\phi_m\) preserve \(C\) channels, while \(\phi_{\mathrm{local}}\) combines depthwise and pointwise convolutions with GELU. Each serialization \(\mathcal S_d\) produces an \(HW\times C\) sequence in row-major order from the original, horizontally flipped, transposed, or horizontally flipped transposed layout, corresponding to LR, RL, TB, and BT. LN is channel-wise layer normalization, and \(\gamma_m\) is a learned scalar residual gate. The superscript \(\mathrm{sparse}\) refers to attention selection, not spatial sparsity after refinement.

\subsubsection{Consensus weighting and compensation}

A \(1\times1\) projection \(p_{\mathrm{rel}}\) produces the scalar structural representation \(S_t^{\mathrm{rel}}\). Its normalized gradient discrepancy \(D_{\mathrm{rel}}\) with visible luminance helps predict whether this evidence is suitable for transfer:

\begin{equation}
\begin{aligned}
S_t^{\mathrm{rel}}&=p_{\mathrm{rel}}(F_t^{\mathrm{sparse}}),\\
D_{\mathrm{rel}}&=|\mathcal N(G_y)-\mathcal N(\mathcal G(S_t^{\mathrm{rel}}))|,\\
M_{\mathrm{rel}}&=\sigma\!\left(f_{\mathrm{rel}}([F_v,F_t^{\mathrm{sparse}},D_{\mathrm{rel}}])\right),\\
M_{\mathrm{guide}}&=M_{\mathrm{need}}\odot M_{\mathrm{rel}}.
\end{aligned}
\label{eq:method_reliability}
\end{equation}

The convolutional reliability predictor \(f_{\mathrm{rel}}\) uses cross-modal context to assess thermal usefulness beyond gradient agreement alone. The resulting \(M_{\mathrm{guide}}\) weights the visible and thermal branches below. In RSDM, it also weights thermal gradients to construct \(B_t\) and conditions the predictions of \(K\) and \(\Delta I\).

\begin{equation}
\begin{aligned}
F_v^{\mathrm{keep}}&=(1-M_{\mathrm{guide}})\odot F_v,\\
F_t^{\mathrm{comp}}&=M_{\mathrm{guide}}\odot F_t^{\mathrm{sparse}},\\
F_v^g&=F_v+\tanh(\gamma_f)
f_{\mathrm{fuse}}([F_v^{\mathrm{keep}},F_t^{\mathrm{comp}}]).
\end{aligned}
\label{eq:method_consensus_fusion}
\end{equation}

The branches \(F_v^{\mathrm{keep}}\) and \(F_t^{\mathrm{comp}}\) emphasize visible evidence at low-guidance locations and thermal compensation at high-guidance locations, respectively. The original \(F_v\) is preserved by the residual connection. The fusion predictor \(f_{\mathrm{fuse}}\) maps \(2C\) channels to \(C\), with learned scalar gate \(\gamma_f\). The demand and reliability predictors have independent parameters and learn through the enhancement losses. \(M_{\mathrm{rel}}\) is a task-learned weight, without separate reliability-label supervision.

\subsection{Retinex-Based Spatial Diffusion Module}
\label{sec:method_RSDM}

Drawing on classical spatial diffusion~\cite{perona1990scale} and learned anisotropic diffusion~\cite{metzger2023guided}, RSDM refines log-illumination through deterministic propagation with spatially adaptive diffusion coefficients. Let \(y\) denote the observed log-luminance, \(I^{(n)}\) the log-illumination after \(n\) updates, and \(R\) the estimated log-reflectance. Propagation Parameter Construction (PPC) initializes illumination and constructs adaptive diffusion coefficients and thermal boundary responses. Iterative Illumination Propagation (IIP) uses these parameters to refine illumination. Retinex Prior Reconstruction and Injection (RPRI) then uses the final estimate to compute a luminance gain shared across the three RGB channels. 

\subsubsection{Propagation Parameter Construction (PPC)}

The initial state is a local average of clipped log-luminance:

\begin{equation}
y=\mathcal C_{[-12,0]}(\log(Y+\varepsilon)),\qquad
I^{(0)}=\operatorname{AvgPool}_{7\times7}(y).
\label{eq:method_log_init}
\end{equation}

The average uses a unit stride and three pixels of zero padding on each side, with padded values included in the mean. Define the forward gradient as \(\nabla_+X=(\delta_x^+X,\delta_y^+X)\) and the forward flux-difference operator as \(\mathcal D_+(P_x,P_y)=\delta_x^+P_x+\delta_y^+P_y\), where \(P_x,P_y\) are the horizontal and vertical components of a vector field. Both operators set the corresponding directional differences to zero at the terminal boundaries. A dedicated \(1\times1\) projection \(p_b\), independent of \(p_{\mathrm{rel}}\), constructs the scalar thermal boundary representation \(S_t^b\). Let \(g_y=\mathcal G(y)\) and \(g_t=\mathcal G(S_t^b)\) denote the two gradient-magnitude cues:

\begin{equation}
\begin{aligned}
S_t^b&=p_b(F_t^{\mathrm{sparse}}),\\
B_t&=\mathcal D_+(M_{\mathrm{guide}}\odot\nabla_+S_t^b),\\
K&=\sigma\!\left(f_{\mathrm{diff}}([y,I^{(0)},M_{\mathrm{guide}},g_y,g_t])\right).
\end{aligned}
\label{eq:method_boundary_diffusion}
\end{equation}

The signed thermal boundary response \(B_t\) uses gradients attenuated by \(M_{\mathrm{guide}}\) where joint guidance is weak. The five cues in Eq.~\eqref{eq:method_boundary_diffusion} jointly determine the spatially adaptive diffusion coefficient \(K\). Two \(3\times3\) convolutions with 16 hidden channels and an intervening GELU map the cues to one channel, followed by a sigmoid. Unlike the raw-input gradient magnitudes $G_y$ and $G_t$, the cues $g_y$ and $g_t$ are computed from the observed log-luminance and the projected thermal structural representation, respectively, without spatial normalization.

\subsubsection{Iterative Illumination Propagation (IIP)}

IIP starts from the local log-luminance average \(I^{(0)}\) computed by PPC. At step \(n\), the illumination gradients are weighted by the spatially adaptive coefficient \(K\). The forward flux-difference operator \(\mathcal D_+\) transforms the weighted gradient field into a diffusion-inspired spatial response \(D^{(n)}\). The update further incorporates the discrepancy from the observed log-luminance \(y\) and the signed thermal boundary response \(B_t\). For \(T\) steps, the recurrence is

\begin{equation}
\begin{aligned}
D^{(n)}&=\mathcal D_+(K\odot\nabla_+I^{(n)}),\\
q^{(n)}&=(I^{(n)}-y)-\alpha D^{(n)}+\beta B_t,\\
I^{(n+1)}&=\mathcal C_{[-12,0]}(I^{(n)}-\eta q^{(n)}),
\quad n=0,\ldots,T-1.
\end{aligned}
\label{eq:method_propagation}
\end{equation}

Subtracting \(\eta q^{(n)}\) moves the estimate toward \(y\) through the data term, adds the spatial response \(\eta\alpha D^{(n)}\), and applies the boundary correction \(-\eta\beta B_t\). The guidance map weights the thermal gradients used to construct \(B_t\) in Eq.~\eqref{eq:method_boundary_diffusion}. PPC computes \(K\) and \(B_t\) once per input pair. IIP reuses these maps at every step and recomputes \(D^{(n)}\) from the current illumination. The three shared trainable scalars \((\alpha,\beta,\eta)\) are initialized to \((0.2,0.1,0.2)\) and clipped to \([0,1]\) before the loop. The updates use 32-bit floating-point arithmetic, with the illumination clipped to \([-12,0]\) after each step. The complete model performs five iterations ($T=5$), 
yielding the final log-illumination estimate $I^{(5)}$. Using forward differences for both gradient extraction and flux differentiation yields a directional, diffusion-inspired propagation rule rather than a gradient descent scheme for a standard diffusion energy.

\subsubsection{Retinex Prior Reconstruction and Injection (RPRI)}

RPRI uses the final IIP state \(I^{(T)}\) in two places. Subtraction from \(y\) yields the log-reflectance estimate \(R\). A learned predictor also takes \(I^{(T)}\), the guidance map \(M_{\mathrm{guide}}\), and the visible luminance \(Y\) as inputs to adjust the target log-illumination:

\begin{equation}
\begin{aligned}
R&=\mathcal C_{[-12,12]}(y-I^{(T)}),\\
\Delta I&=f_{\mathrm{ill}}([I^{(T)},M_{\mathrm{guide}},Y]),\\
I_{\mathrm{tar}}&=\mathcal C_{[-12,2]}(I^{(T)}+\Delta I).
\end{aligned}
\label{eq:method_target_illumination}
\end{equation}

Here, \(f_{\mathrm{ill}}\) predicts the log-illumination correction \(\Delta I\), and \(I_{\mathrm{tar}}\) is the target log-illumination. The correction predictor \(f_{\mathrm{ill}}\) has its own two \(3\times3\) convolutions with 16 hidden channels and an intervening GELU. Its last convolution outputs a signed correction. When clipping is inactive, $R+I_{\mathrm{tar}}=y+\Delta I$. Thus, the propagated illumination state influences the reconstructed brightness through the correction predictor. The RGB prior is reconstructed as

\begin{equation}
\begin{aligned}
\widehat y&=\mathcal C_{[-12,2]}(R+I_{\mathrm{tar}}),\qquad
\widehat Y=\mathcal C_{[0,1]}(\exp(\widehat y)),\\
s&=\mathcal C_{[0,5]}\!\left(\frac{\widehat Y}{Y+\varepsilon}\right),\qquad
I_{\mathrm{prior}}=\mathcal C_{[0,1]}(I_{\mathrm{low}}\odot s).
\end{aligned}
\label{eq:method_rgb_prior}
\end{equation}

The maps \(\widehat y,\widehat Y\) are reconstructed log-luminance and luminance. The bounded gain \(s\) is shared across RGB channels, preserving their ratios before clipping. A \(3\times3\) projection \(\phi_{\mathrm{prior}}\) maps the prior to \(C\) channels and injects the resulting features through the learned weight \(\tanh(\tau)\), with \(\tau\) initialized to zero:

\begin{equation}
F_r=F_v^g+\tanh(\tau)\phi_{\mathrm{prior}}(I_{\mathrm{prior}}).
\label{eq:method_prior_injection}
\end{equation}

The injected feature \(F_r\) enters the RGB residual reconstruction in Eq.~\eqref{eq:method_output}, while \(R\) contributes only through the prior.

\subsection{Loss function}
\label{sec:method_losses}

Let \(I_{\mathrm{gt}}\) be the normally exposed RGB reference and \(Y_{\mathrm{gt}}=\mathcal Y(I_{\mathrm{gt}})\) its luminance. The luminance error is \(E_Y=\mathcal Y(\widehat I)-Y_{\mathrm{gt}}\). Full-resolution losses use the cropped \(H_0\times W_0\) grid, and \(\|\cdot\|_1\) denotes the elementwise mean absolute value. The reconstruction loss is

\begin{equation}
\begin{aligned}
\mathcal L_{\mathrm{rec}}={}&
\|\widehat I-I_{\mathrm{gt}}\|_1
+0.03\mathcal L_{\mathrm{LPIPS}}(\widehat I,I_{\mathrm{gt}})\\
&+0.03\|\widehat I_s-\mathcal B(I_{\mathrm{gt}})\|_1\\
&+0.3\left(
\|S_x*E_Y\|_1+\|S_y*E_Y\|_1
\right).
\end{aligned}
\label{eq:loss_rec}
\end{equation}

The perceptual loss \(\mathcal L_{\mathrm{LPIPS}}\)~\cite{zhang2018lpips} uses frozen VGG features with RGB inputs mapped to \([-1,1]\). The operator \(\mathcal B\) bilinearly resizes the reference to the auxiliary prediction size, \(S_x,S_y\) are horizontal and vertical Sobel kernels, and \(*\) denotes convolution. The weights of perceptual, auxiliary, and gradient supervision are set to 0.03, 0.03, and 0.3, respectively. The prior loss \(\mathcal L_{\mathrm{prior}}\) directly supervises \(I_{\mathrm{prior}}\) through a Charbonnier penalty, allowing it to learn independently of the feature-injection gate:

\begin{equation}
\mathcal L_{\mathrm{prior}}=
\frac1{N_e}\sum_{j=1}^{N_e}
\sqrt{\left([I_{\mathrm{prior}}]_j-[I_{\mathrm{gt}}]_j\right)^2+\varepsilon_c^2}.
\label{eq:method_prior_loss}
\end{equation}

Here, \(j\) indexes the \(N_e=3H_0W_0\) RGB elements, and \(\varepsilon_c=10^{-3}\) smooths the absolute-error penalty. A detached relative luminance-deficit map \(D_{\mathrm{gt}}\in[0,1]^{H_0\times W_0\times1}\) spatially weights the guidance regularizer \(\mathcal L_{\mathrm{guide}}\):

\begin{equation}
\begin{aligned}
D_{\mathrm{gt}}&=\operatorname{stopgrad}\!\left[
\mathcal C_{[0,1]}\!\left(
\frac{\operatorname{ReLU}(Y_{\mathrm{gt}}-Y)}{Y_{\mathrm{gt}}+\varepsilon}
\right)\right],\\
\mathcal L_{\mathrm{guide}}&=\|(1-D_{\mathrm{gt}})\odot M_{\mathrm{guide}}\|_1.
\end{aligned}
\label{eq:method_guidance_loss}
\end{equation}

The cropped maps \(Y,M_{\mathrm{guide}}\) share the reference grid, and \(\operatorname{ReLU}(x)=\max(x,0)\). A small \(D_{\mathrm{gt}}\) strengthens the penalty on guidance, whereas a large deficit relaxes it without forcing strong thermal compensation. The total objective is

\begin{equation}
\mathcal L_{\mathrm{total}}=
\mathcal L_{\mathrm{rec}}
+0.05 \mathcal L_{\mathrm{prior}}
+0.005 \mathcal L_{\mathrm{guide}}.
\label{eq:method_total_loss}
\end{equation}

The weights of prior supervision and guidance regularization are set to 0.05 and 0.005, respectively. All loss weights are fixed training hyperparameters. Reference images are used only during training.

\section{Experiments}

We evaluate RADNet on DroneVehicle, KUST4K, and UWOT through comparisons with single-modal and multimodal methods, complexity analysis, ablation studies, and downstream vehicle detection and semantic segmentation.

\subsection{Experimental settings}

DroneVehicle serves as the primary benchmark for comparisons and ablations, with KUST4K and UWOT providing supplementary evaluations under different scene and imaging conditions.

\subsubsection{Datasets}

\textbf{DroneVehicle.}
We adopt the DroneVehicle-derived low-light enhancement benchmark established in RMGNet~\cite{UWOT}, which is constructed from paired visible and thermal images in DroneVehicle~\cite{dronevehicle}. The selected daytime visible images serve as normal-light references, while their corresponding thermal observations are retained as guidance inputs. The benchmark contains 2,000 triplets, each comprising a low-light RGB image, a thermal image, and a normal-light RGB reference. We use 1,600 triplets for training, 200 for validation, and 200 for testing.

\textbf{KUST4K.}
We select a subset of 1,000 visible--thermal image pairs from KUST4K \cite{KUST4K}, with 800 samples used for training, 100 for validation, and 100 for testing. The selected visible images serve as normal-light references, and their low-light counterparts are synthesized using the same degradation procedure as for DroneVehicle. The corresponding thermal observations are retained as guidance inputs.

\textbf{UWOT.}
The UAV weakly aligned Optical-Thermal (UWOT) dataset was introduced by Zhao et al.~\cite{UWOT} in their study of RMGNet. UWOT contains 5,000 triplets and combines UAV-acquired observations with samples derived from DroneVehicle, including both real nighttime images and synthetically degraded low-light images. The visible and thermal observations retain residual spatial misalignment. We adopt the dataset partition of 4,000 training, 500 validation, and 500 test triplets.

\textbf{Low-light image synthesis.}
Following the synthetic degradation protocol adopted in RMGNet~\cite{UWOT}, DroneVehicle and KUST4K inputs are synthesized offline by converting references to linear RGB using the piecewise inverse sRGB transfer function and darkening them with $\alpha_{\mathrm{deg}}\sim U(0.05,0.08)$. To the darkened image $J_d$, we add zero-mean Gaussian read noise with variance $(\sigma_r/255)^2$, $\sigma_r\sim U(2.5,5.0)$, and signal-dependent Gaussian noise with variance $\beta_{\mathrm{noise}}^2J_d$, $\beta_{\mathrm{noise}}\sim U(0.03,0.09)$. Parameters are sampled once per image and shared across pixels and channels, while noise samples are independent across both. After clipping to $[0,1]$ and applying the forward sRGB transfer function, each reference yields one fixed 8-bit low-light image, preserving RGB pixel correspondence and the original thermal observation.

\subsubsection{Implementation details}

RADNet is implemented in PyTorch, and all experiments are conducted on a single NVIDIA GeForce RTX 3090 GPU. RADNet is trained separately on each dataset using the same optimization configuration. We employ the AdamW optimizer for 150 epochs with a batch size of 12 and a training patch size of $256 \times 256$. The initial learning rate is set to $2 \times 10^{-4}$ and reduced to $2 \times 10^{-6}$ using a cosine annealing schedule.

Automatic mixed precision with gradient scaling is enabled during training, and gradient norm clipping with a maximum norm of 1.0 is applied to stabilize optimization. The model is evaluated on the corresponding validation set after each epoch, and the checkpoint achieving the highest validation PSNR is selected for testing. Module and loss-function ablation studies are conducted on DroneVehicle using the same training configuration.

\subsubsection{Evaluation metrics}

Restoration quality is evaluated using peak signal-to-noise ratio (PSNR) and structural similarity index measure (SSIM)~\cite{wang2004ssim}, with higher values indicating better pixel fidelity and structural consistency. Learned perceptual image patch similarity (LPIPS) is additionally reported on DroneVehicle and KUST4K, with lower values indicating greater perceptual similarity to the reference. Model complexity and computational cost are measured using the number of parameters (Params) and floating-point operations (GFLOPs), respectively.

For DroneVehicle and UWOT, we evaluate segmentation consistency using five semantic classes: background, building, road, vehicle, and vegetation. The reference masks are generated by SAM~3~\cite{sam3} from the corresponding normal-light RGB images. We compute IoU and Dice separately for each of the four foreground classes and report their unweighted means as \(\mathrm{mIoU}_{\mathrm{fg}}\) and \(\mathrm{mDice}_{\mathrm{fg}}\), respectively. Overall pixel agreement (ACC) is the proportion of evaluated pixels whose predicted labels match the reference labels, including background pixels.

For KUST4K, a fixed SegFormer model~\cite{xie2021segformer} processes the enhanced RGB images, and its predictions are evaluated against the dataset's segmentation labels using mIoU, mDice, and pixel accuracy (ACC). Metrics are computed from a confusion matrix accumulated over the test set. IoU and Dice are averaged across the eight semantic classes, excluding classes absent from both predictions and references. Unlabeled pixels are ignored.

Downstream vehicle detection is evaluated using $\mathrm{mAP}_{50}$, $\mathrm{mAP}_{50:95}$, and recall. $\mathrm{mAP}_{50}$ uses an intersection-over-union threshold of 0.50, whereas $\mathrm{mAP}_{50:95}$ averages results over thresholds from 0.50 to 0.95 in increments of 0.05.

\subsection{Results and analysis}

\subsubsection{Quantitative comparison}

``Multi'' denotes our thermal-input variants of Retinexformer~\cite{Retinexformer}, DarkIR~\cite{darkir}, and ICLRNet~\cite{xu2026iclr}. Three-channel RGB and single-channel thermal images are concatenated, and the first input projection is expanded from three to four channels. The remaining architecture, RGB output, training objective, optimizer, and learning-rate schedule are retained from each baseline. These citations refer to the base architectures. All compared methods are retrained separately on each dataset using identical training, validation, and test partitions. Geometric augmentations are synchronized across the available inputs and reference images.

Table~\ref{tab:dronevehicle_comparison} shows that RADNet achieves the best results across all three restoration metrics. Compared with the strongest competitor for each metric, RADNet improves PSNR by 0.74 dB and SSIM by 0.0353 over RMGNet, while reducing LPIPS by 0.0231 compared with NAID. As shown in Table~\ref{tab:kust4k_comparison}, RADNet improves PSNR by 0.11 dB over RT-X Net and SSIM by 0.0126 over RMGNet, while reducing LPIPS by 0.0015 compared with RMGNet. Although the PSNR and LPIPS gains are modest, RADNet consistently achieves the best results across the three metrics. On UWOT, Table~\ref{tab:uwot_comparison} shows that RADNet surpasses RMGNet by 0.57 dB in PSNR and 0.0175 in SSIM.
 
\begin{table}[!htbp]
\linespread{1}\selectfont
\centering
\caption{Quantitative comparison of representative single-modal
and multimodal low-light image enhancement methods on the
DroneVehicle dataset. The best results are highlighted in bold.}
\label{tab:dronevehicle_comparison}

\fontsize{10pt}{12pt}\selectfont
\setlength{\tabcolsep}{4pt}
\renewcommand{\arraystretch}{1.05}

\begin{adjustbox}{max width=\linewidth}
\begin{tabular}{lcccccc}
\toprule

\textbf{Method} &
\textbf{Venue} &
\textbf{PSNR (dB)$\uparrow$} &
\textbf{SSIM$\uparrow$} &
\textbf{LPIPS$\downarrow$} &
\textbf{Params (M)$\downarrow$} &
\textbf{GFLOPs$\downarrow$} \\

\midrule

\multicolumn{7}{c}{\textit{Single-Modal Methods}} \\

\midrule

LEDNet~\cite{zhou2022lednet}
& ECCV'22 & 22.11 & 0.5468 & 0.5746 & 7.41 & 31.24 \\

Uformer~\cite{UFormer}
& CVPR'22 & 22.16 & 0.5298 & 0.5629 & 5.29 & 22.35 \\

Retinexformer~\cite{Retinexformer}
& ICCV'23 & 22.32 & 0.5782 & 0.5595 & 1.61 & 31.34 \\

MambaLLIE~\cite{MambaLLIE}
& NeurIPS'24 & 22.36 & 0.6152 & 0.5204 & 4.39 & 62.78 \\

CWNet~\cite{cwnet}
& ICCV'25 & 22.33 & 0.6022 & 0.5146 & 1.29 & 20.34 \\

HVI-CIDNet~\cite{hvi}
& CVPR'25 & 22.34 & 0.6039 & 0.5098 & 1.88 & 16.27 \\

LYT-Net~\cite{lyt}
& SPL'25 & 22.31 & 0.5983 & 0.5411 &
\textbf{0.04} & \textbf{6.93} \\

DarkIR~\cite{darkir}
& CVPR'25 & 22.38 & 0.6188 & 0.5357 & 3.32 & 12.33 \\

SG-LLIE~\cite{dong2025towards}
& CVPRW'25 & 22.39 & 0.6069 & 0.5101 & 12.67 & 33.60 \\

ICLRNet~\cite{xu2026iclr}
& AAAI'26 & 22.41 & 0.6359 & 0.5035 & 4.47 & 30.63 \\

\midrule

\multicolumn{7}{c}{\textit{Multimodal Methods}} \\

\midrule

Retinexformer-Multi
& ICCV'23 & 22.58 & 0.6665 & 0.5125 & 1.62 & 33.67 \\

NAID~\cite{xu2024naid}
& TMM'25 & 22.72 & 0.5615 & 0.4507 & 35.06 & 52.06 \\

RT-X Net~\cite{jha2025rt}
& ICIP'25 & 22.78 & 0.6462 & 0.4616 & 1.64 & 158.80 \\

DarkIR-Multi
& CVPR'25 & 22.47 & 0.6529 & 0.4919 & 3.32 & 14.54 \\

ICLRNet-Multi
& AAAI'26 & 22.77 & 0.6745 & 0.4736 & 4.67 & 35.43 \\

RMGNet~\cite{UWOT}
& arxiv'26 & 22.88 & 0.6899 & 0.4512 & 2.93 & 30.89 \\

\midrule

\textbf{Ours}
& --
& \textbf{23.62}
& \textbf{0.7252}
& \textbf{0.4276}
& 2.88
& 24.34 \\

\bottomrule
\end{tabular}
\end{adjustbox}

\end{table}

\begin{table}[!htbp]
\linespread{1}\selectfont
\centering
\caption{Quantitative comparison of representative single-modal
and multimodal low-light image enhancement methods on the
KUST4K dataset. The best results are highlighted in bold.}
\label{tab:kust4k_comparison}

\fontsize{10pt}{12pt}\selectfont
\setlength{\tabcolsep}{4pt}
\renewcommand{\arraystretch}{1.05}

\begin{adjustbox}{max width=\linewidth}
\begin{tabular}{lcccccc}
\toprule

\textbf{Method} &
\textbf{Venue} &
\textbf{PSNR (dB)$\uparrow$} &
\textbf{SSIM$\uparrow$} &
\textbf{LPIPS$\downarrow$} &
\textbf{Params (M)$\downarrow$} &
\textbf{GFLOPs$\downarrow$} \\

\midrule

\multicolumn{7}{c}{\textit{Single-Modal Methods}} \\

\midrule

LEDNet~\cite{zhou2022lednet}
& ECCV'22 & 23.58 & 0.8388 & 0.3668 & 7.41 & 34.50 \\

Uformer~\cite{UFormer}
& CVPR'22 & 24.00 & 0.8525 & 0.3462 & 5.29 & 23.59 \\

Retinexformer~\cite{Retinexformer}
& ICCV'23 & 24.19 & 0.8671 & 0.3108 & 1.61 & 20.57 \\

MambaLLIE~\cite{MambaLLIE}
& NeurIPS'24 & 24.25 & 0.8875 & 0.3045 & 4.39 & 62.78 \\

CWNet~\cite{cwnet}
& ICCV'25 & 24.53 & 0.8733 & 0.3117 & 1.29 & 21.69 \\

HVI-CIDNet~\cite{hvi}
& CVPR'25 & 24.41 & 0.8606 & 0.3216 & 1.88 & 15.67 \\

LYT-Net~\cite{lyt}
& SPL'25 & 24.22 & 0.8564 & 0.3325 &
\textbf{0.04} & \textbf{7.26} \\

DarkIR~\cite{darkir}
& CVPR'25 & 24.56 & 0.8703 & 0.3268 & 3.32 & 12.89 \\

SG-LLIE~\cite{dong2025towards}
& CVPRW'25 & 24.60 & 0.9086 & 0.2985 & 12.67 & 33.96 \\

ICLRNet~\cite{xu2026iclr}
& AAAI'26 & 24.69 & 0.8969 & 0.2971 & 4.47 & 31.91 \\

\midrule

\multicolumn{7}{c}{\textit{Multimodal Methods}} \\

\midrule

Retinexformer-Multi
& ICCV'23 & 24.65 & 0.8735 & 0.3229 & 1.62 & 34.41 \\

NAID~\cite{xu2024naid}
& TMM'25 & 24.57 & 0.7604 & 0.3265 & 35.06 & 52.06 \\

RT-X Net~\cite{jha2025rt}
& ICIP'25 & 24.94 & 0.8758 & 0.2935 & 1.64 & 198.50 \\

DarkIR-Multi
& CVPR'25 & 24.81 & 0.8859 & 0.2868 & 3.32 & 14.54 \\

ICLRNet-Multi
& AAAI'26 & 24.67 & 0.8878 & 0.2832 & 4.67 & 31.91 \\

RMGNet~\cite{UWOT}
& arxiv'26 & 24.87 & 0.9133 & 0.2821 & 2.94 & 32.15 \\

\midrule

\textbf{Ours}
& --
& \textbf{25.05}
& \textbf{0.9259}
& \textbf{0.2806}
& 2.88
& 24.34 \\

\bottomrule
\end{tabular}
\end{adjustbox}

\end{table}

\begin{table}[!htbp]
\linespread{1}\selectfont
\centering
\caption{Quantitative comparison of representative single-modal
and multimodal low-light image enhancement methods on the
UWOT dataset. The best results are highlighted in bold.}
\label{tab:uwot_comparison}

\fontsize{10pt}{12pt}\selectfont
\setlength{\tabcolsep}{5pt}
\renewcommand{\arraystretch}{1.05}

\begin{adjustbox}{max width=\linewidth}
\begin{tabular}{lccccc}
\toprule

\textbf{Method} &
\textbf{Venue} &
\textbf{PSNR (dB)$\uparrow$} &
\textbf{SSIM$\uparrow$} &
\textbf{Params (M)$\downarrow$} &
\textbf{GFLOPs$\downarrow$} \\

\midrule

\multicolumn{6}{c}{\textit{Single-Modal Methods}} \\

\midrule

LEDNet~\cite{zhou2022lednet}
& ECCV'22 & 23.64 & 0.7295 & 7.41 & 34.44 \\

Uformer~\cite{UFormer}
& CVPR'22 & 23.78 & 0.6445 & 5.29 & 24.00 \\

Retinexformer~\cite{Retinexformer}
& ICCV'23 & 24.06 & 0.7037 & 1.61 & 34.04 \\

MambaLLIE~\cite{MambaLLIE}
& NeurIPS'24 & 24.21 & 0.6935 & 4.39 & 65.51 \\

SG-LLIE~\cite{dong2025towards}
& CVPRW'25 & 23.88 & 0.6259 & 12.67 & 35.80 \\

CWNet~\cite{cwnet}
& ICCV'25 & 24.01 & 0.6745 & 1.29 & 21.69 \\

HVI-CIDNet~\cite{hvi}
& CVPR'25 & 24.18 & 0.6826 & 1.88 & \textbf{7.57} \\

LYT-Net~\cite{lyt}
& SPL'25 & 24.10 & 0.6921
& \textbf{0.04} & 13.61 \\

DarkIR~\cite{darkir}
& CVPR'25 & 24.13 & 0.6831 & 3.32 & 14.23 \\

ICLRNet~\cite{xu2026iclr}
& AAAI'26 & 24.31 & 0.6959 & 4.47 & 31.91 \\

\midrule

\multicolumn{6}{c}{\textit{Multimodal Methods}} \\

\midrule

Retinexformer-Multi
& ICCV'23 & 25.05 & 0.8260 & 1.62 & 34.42 \\

NAID~\cite{xu2024naid}
& TMM'25 & 24.47 & 0.7204  & 35.06 & 52.06 \\

RT-X Net~\cite{jha2025rt}
& ICIP'25 & 24.53 & 0.7364 & 1.64 & 992.49 \\

DarkIR-Multi
& CVPR'25 & 24.59 & 0.7010 & 3.32 & 14.54 \\

ICLRNet-Multi
& AAAI'26 & 25.16 & 0.7545 & 4.67 & 36.77 \\

RMGNet~\cite{UWOT}
& arxiv'26 & 25.38 & 0.8439 & 2.93 & 30.89 \\

\midrule

\textbf{Ours}
& --
& \textbf{25.95}
& \textbf{0.8614}
& 2.88
& 25.23 \\

\bottomrule
\end{tabular}
\end{adjustbox}

\end{table}

\textbf{Model complexity.}
RADNet contains 2.88 million parameters. The reported computational costs are 24.34 GFLOPs on DroneVehicle and KUST4K, and 25.23 GFLOPs on UWOT. Compared with ICLRNet-Multi, which contains 4.67 million parameters, RADNet reduces the parameter count by approximately 38.3\% while achieving higher reconstruction quality. Its reported GFLOPs are also lower than those of ICLRNet-Multi on all three datasets. Although several lightweight methods require fewer parameters or operations, RADNet provides a favorable balance between restoration quality and model complexity.

\subsubsection{Qualitative comparison}

\begin{figure}[!htbp]
\linespread{1}\selectfont
    \centering
    \includegraphics[width=\linewidth,height=0.58\textheight,keepaspectratio]{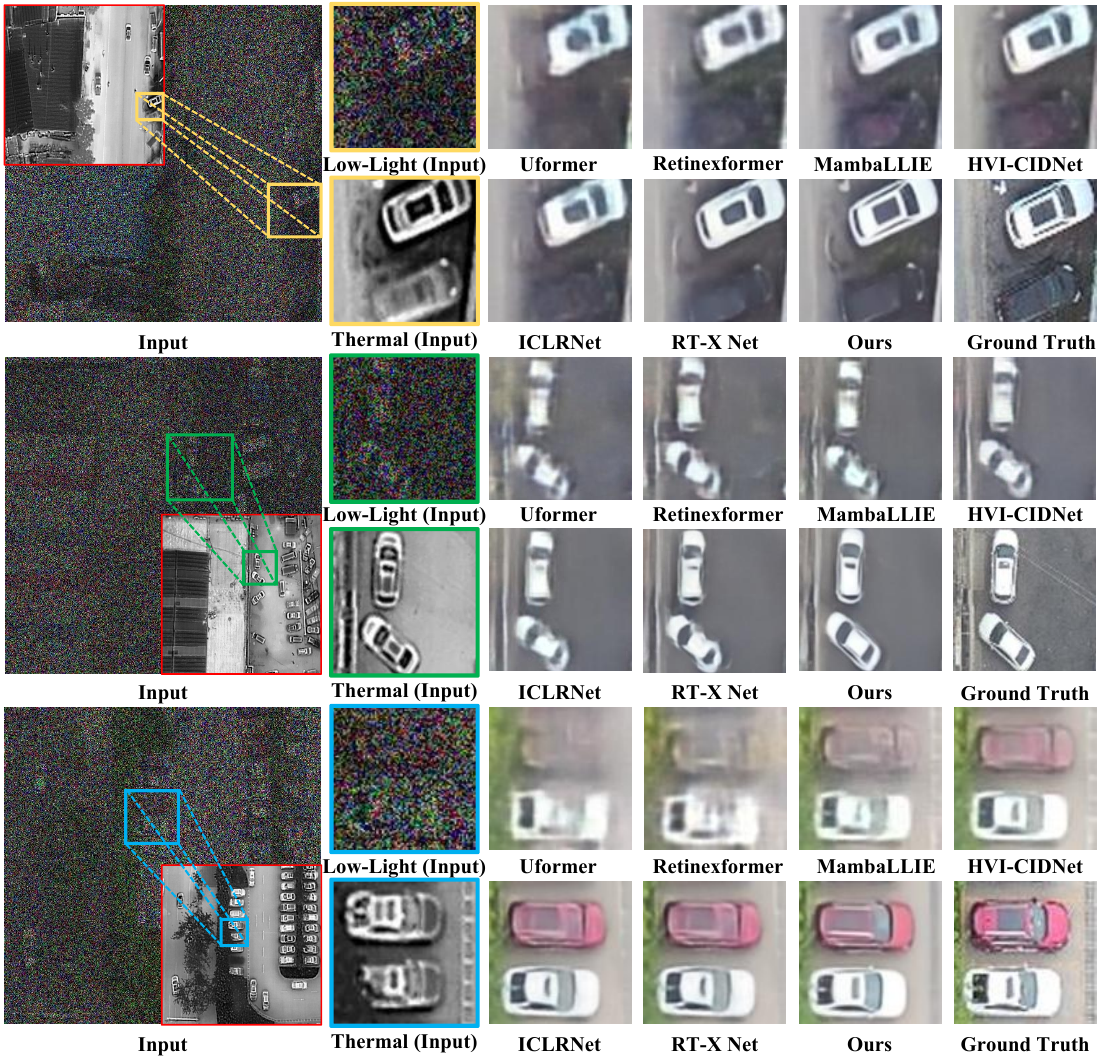}
    \caption{Qualitative comparison on DroneVehicle. Colored boxes indicate the regions shown in the enlarged views.}
    \label{fig:qualitative_dronevehicle}
\end{figure}

\begin{figure}[!htbp]
\linespread{1}\selectfont
    \centering
    \includegraphics[width=\linewidth]{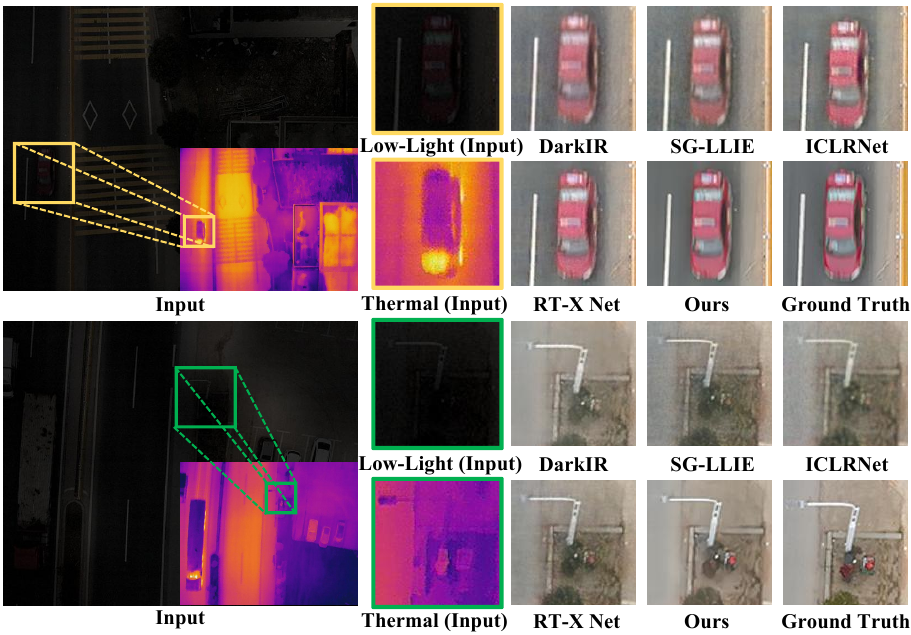}
    \caption{Qualitative comparison on KUST4K. Colored boxes indicate the regions shown in the enlarged views.}
    \label{fig:qualitative_kust4k}
\end{figure}

\begin{figure}[!htbp]
\linespread{1}\selectfont
    \centering
    \includegraphics[width=\linewidth]{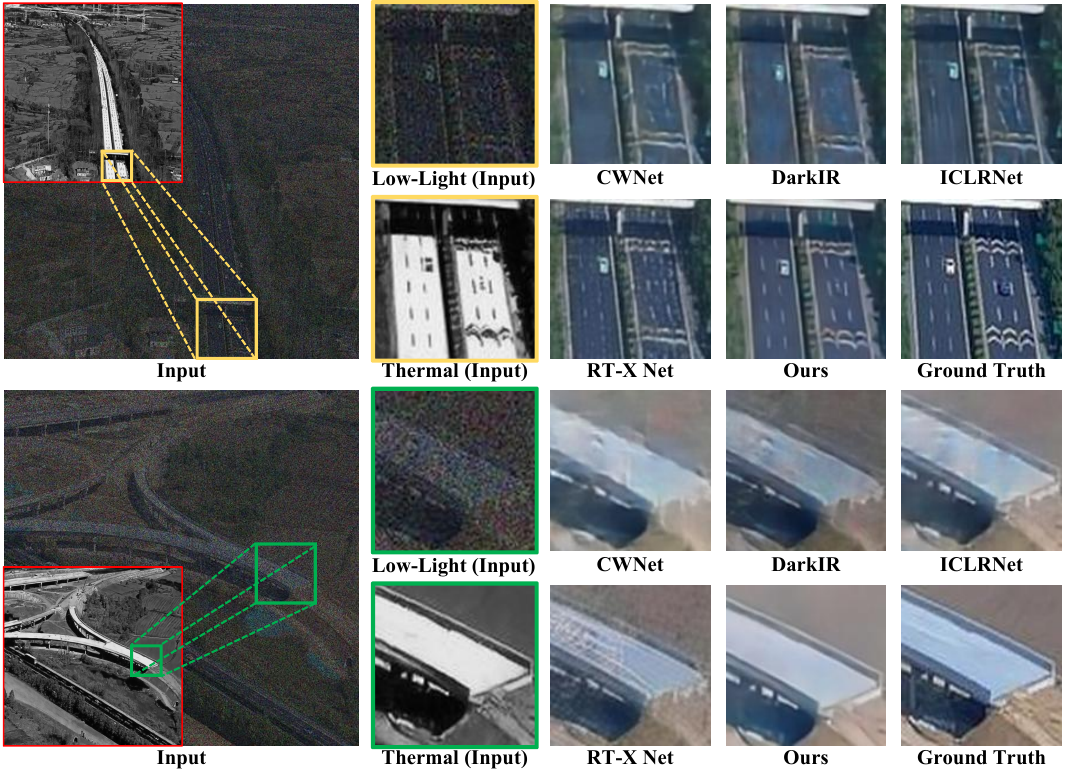}
    \caption{Qualitative comparison on UWOT. Colored boxes indicate the regions shown in the enlarged views.}
    \label{fig:qualitative_uwot}
\end{figure}

In Fig.~\ref{fig:qualitative_dronevehicle}, RADNet recovers clearer vehicle contours and window boundaries while preserving the distinct colors and shapes of adjacent vehicles. In Fig.~\ref{fig:qualitative_kust4k}, RADNet preserves vehicle color and window structure and recovers thin traffic-facility structures more clearly, consistent with its improved SSIM. In Fig.~\ref{fig:qualitative_uwot}, RADNet restores more distinct road markings and coherent roof boundaries, with fewer stripe-like artifacts than RT-X Net in the second example. However, fine textures remain smoother than the reference under severe degradation.
 
\subsection{Ablation studies}

We conduct quantitative ablations of the network modules, propagation design, and loss functions on DroneVehicle. We additionally visualize the internal consensus-guidance
maps on a representative UWOT example.

\subsubsection{Ablation of network modules}

Table~\ref{tab:module_ablation} shows that both AGEM and RSDM improve restoration quality when added individually to the baseline. Their combination achieves the best results, with 23.62~dB PSNR, 0.7252 SSIM, and 0.4276 LPIPS. Compared with the baseline without either module, the full model improves PSNR and SSIM by 1.18~dB and 0.0574, respectively, and reduces LPIPS by 0.0295. It further increases PSNR by 0.11~dB over the AGEM-only variant and by 0.10~dB over the RSDM-only variant.

\begin{table}[!htbp]
\linespread{1}\selectfont
\centering
\caption{Ablation study of AGEM and RSDM
on the DroneVehicle dataset.
The best results are highlighted in bold.}
\label{tab:module_ablation}

\fontsize{10pt}{12pt}\selectfont
\setlength{\tabcolsep}{12pt}
\renewcommand{\arraystretch}{1.05}

\begin{adjustbox}{max width=\linewidth}
\begin{tabular}{ccccc}
\toprule

\textbf{AGEM} &
\textbf{RSDM} &
\textbf{PSNR (dB)$\uparrow$} &
\textbf{SSIM$\uparrow$} &
\textbf{LPIPS$\downarrow$} \\

\midrule

$\times$ & $\times$ &
22.44 & 0.6678 & 0.4571 \\

$\checkmark$ & $\times$ &
23.51 & 0.7220 & 0.4299 \\

$\times$ & $\checkmark$ &
23.52 & 0.7227 & 0.4289 \\

$\checkmark$ & $\checkmark$ &
\textbf{23.62} &
\textbf{0.7252} &
\textbf{0.4276} \\

\bottomrule
\end{tabular}
\end{adjustbox}

\end{table}

\subsubsection{Visualization of consensus guidance}
\label{sec:consensus_guidance_analysis}

\begin{figure}[t]
    \centering
    \includegraphics[width=\linewidth]{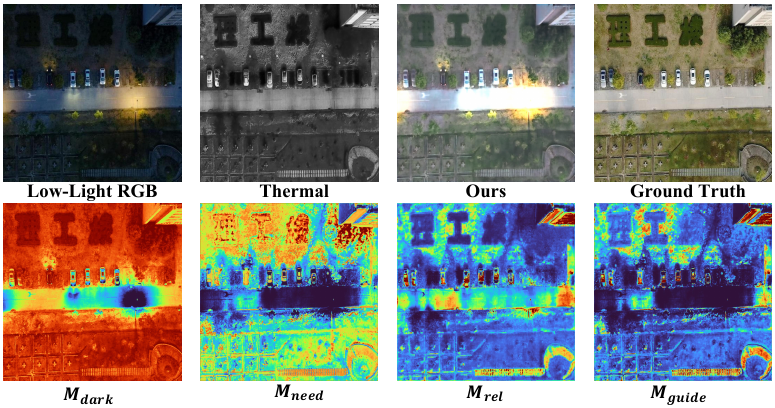}
    \caption{Visualization of AGEM guidance on UWOT. Top: low-light RGB input, thermal input, enhanced output, and reference. Bottom: $M_{\mathrm{dark}}$, $M_{\mathrm{need}}$, $M_{\mathrm{rel}}$, and $M_{\mathrm{guide}}$. The reference is shown for comparison and is not used to compute these maps during inference.}
    \label{fig:consensus_guidance_uwot}
\end{figure}

Figure~\ref{fig:consensus_guidance_uwot} illustrates AGEM guidance on a UWOT example. The darkness cue $M_{\mathrm{dark}}$ and the learned demand and transfer-reliability maps exhibit different spatial responses. Their joint guidance, $M_{\mathrm{guide}}=M_{\mathrm{need}}\odot M_{\mathrm{rel}}$, attenuates thermal compensation wherever either learned factor is small. This visualization illustrates task-learned gating behavior rather than calibrated reliability.

\subsubsection{Ablation of iterative illumination propagation in RSDM}

\label{sec:RSDM_propagation_ablation}
\begin{table}[t]
    \centering
    \caption{Ablation of RSDM and its illumination propagation on DroneVehicle. Best results are in bold.}
    \label{tab:RSDM_propagation_ablation}
    \fontsize{10pt}{12pt}\selectfont
    \setlength{\tabcolsep}{4pt}
    \begin{tabular}{lccc}
        \toprule
        Variant & PSNR (dB)$\uparrow$ & SSIM$\uparrow$
        & LPIPS$\downarrow$ \\
        \midrule
        Without RSDM (AGEM only)
        & 23.51 & 0.7220 & 0.4299 \\
        Without IIP updates (\(T=0\))
        & 23.02 & 0.6944 & 0.4428 \\
        IIP replaced by a CNN
        & 23.01 & 0.6944 & 0.4425 \\
        Without thermal boundary term
        & 23.02 & 0.6966 & 0.4412 \\
        Ours
        & \textbf{23.62} & \textbf{0.7252}
        & \textbf{0.4276} \\
        \bottomrule
    \end{tabular}
\end{table}

Table~\ref{tab:RSDM_propagation_ablation} evaluates RSDM with five IIP steps and three partial variants. These variants disable IIP updates ($T=0$), replace them with a
residual CNN, or omit $\beta B_t$ while retaining $T=5$ and thermal-conditioned $K$. They retain prior reconstruction, injection, and supervision, which are absent in the
AGEM-only baseline. The CNN uses two $3\times3$ convolutions with eight hidden channels and GELU to predict an illumination residual from $[y,I^{(0)},K,B_t,M_{\mathrm{guide}}]$. The complete model achieves the best results across all three metrics. 

\subsubsection{Ablation of loss functions}

Table~\ref{tab:loss_ablation} compares three loss configurations on DroneVehicle. The baseline uses the reconstruction loss $\mathcal{L}_{\mathrm{rec}}$ defined in Section~3.4. It comprises pixel, perceptual, and gradient losses, as well as an auxiliary reconstruction loss that supervises the network's side output. This baseline yields a PSNR of 23.48~dB, an SSIM of 0.7211, and an LPIPS of 0.4293.

\begin{table}[!htbp]
\linespread{1}\selectfont
\centering
\caption{Ablation study of different loss function
configurations on the DroneVehicle dataset.
The best results are highlighted in bold.}
\label{tab:loss_ablation}

\fontsize{10pt}{12pt}\selectfont
\setlength{\tabcolsep}{5pt}
\renewcommand{\arraystretch}{1.05}

\begin{adjustbox}{max width=\linewidth}
\begin{tabular}{cccccc}
\toprule

$\mathcal{L}_{\mathrm{rec}}$ &
$\mathcal{L}_{\mathrm{prior}}$ &
$\mathcal{L}_{\mathrm{guide}}$ &
\textbf{PSNR (dB)$\uparrow$} &
\textbf{SSIM$\uparrow$} &
\textbf{LPIPS$\downarrow$} \\

\midrule

$\checkmark$ &  &  &
23.48 & 0.7211 & 0.4293 \\

$\checkmark$ & $\checkmark$ &  &
23.52 & 0.7221 & 0.4287 \\

$\checkmark$ & $\checkmark$ & $\checkmark$ &
\textbf{23.62} & \textbf{0.7252} & \textbf{0.4276} \\

\bottomrule
\end{tabular}
\end{adjustbox}

\end{table}

The prior loss $\mathcal{L}_{\mathrm{prior}}$ directly penalizes the discrepancy between the reconstructed RGB prior and the reference image. Joint supervision with $\mathcal{L}_{\mathrm{rec}}$ and $\mathcal{L}_{\mathrm{prior}}$ yields modest improvements over the baseline. PSNR reaches 23.52~dB and SSIM reaches 0.7221, while LPIPS falls to 0.4287. The full objective, which includes the guidance regularizer $\mathcal{L}_{\mathrm{guide}}$, achieves the highest PSNR (23.62~dB) and SSIM (0.7252) and the lowest LPIPS (0.4276) among the three configurations. Relative to the baseline, PSNR improves by 0.14~dB, SSIM by 0.0041, and LPIPS decreases by 0.0017.

\subsection{Evaluation on downstream tasks}

We assess the effect of enhancement on vehicle detection and semantic segmentation using downstream models fixed across enhancement methods.

\subsubsection{Vehicle detection}

Vehicle detection is conducted on DroneVehicle using a fine-tuned YOLOv8m-OBB detector~\cite{jocher2023yolo} with an input size of 512. Four vehicle categories are considered: car, freight car, truck, and bus, with the van category excluded. The same detector weights, preprocessing procedures, and evaluation settings are used for the enhanced RGB images produced by all compared methods. Table~\ref{tab:dronevehicle_detection} reports vehicle detection performance on DroneVehicle. RADNet achieves 69.91\% $\mathrm{mAP}_{50}$, 56.24\% $\mathrm{mAP}_{50:95}$, and 66.25\% recall, outperforming the compared enhancement methods. Relative to RT-X Net, these results represent improvements of 8.72, 9.46, and 9.28 percentage points, respectively. The improvements across both average precision measures and recall indicate that RADNet-enhanced images provide useful information for vehicle detection under the adopted evaluation protocol.

\begin{table}[!htbp]
\linespread{1}\selectfont
\centering
\caption{Quantitative comparison of vehicle detection
performance on the DroneVehicle dataset.
The best results are highlighted in bold.}
\label{tab:dronevehicle_detection}

\small
\setlength{\tabcolsep}{12pt}
\renewcommand{\arraystretch}{1.05}

\begin{tabular}{lccc}
\toprule
\textbf{Method} &
\textbf{mAP50 (\%)$\uparrow$} &
\textbf{mAP50:95 (\%)$\uparrow$} &
\textbf{Recall (\%)$\uparrow$} \\
\midrule

Retinexformer & 32.80 & 25.16 & 44.28 \\
HVI-CIDNet    & 42.82 & 30.57 & 44.27 \\
ICLRNet       & 54.25 & 42.67 & 48.35 \\
RT-X Net      & 61.19 & 46.78 & 56.97 \\
\textbf{Ours} &
\textbf{69.91} &
\textbf{56.24} &
\textbf{66.25} \\

\bottomrule
\end{tabular}
\end{table}

\begin{figure}[!htbp]
\linespread{1}\selectfont
    \centering
    \includegraphics[width=\linewidth]{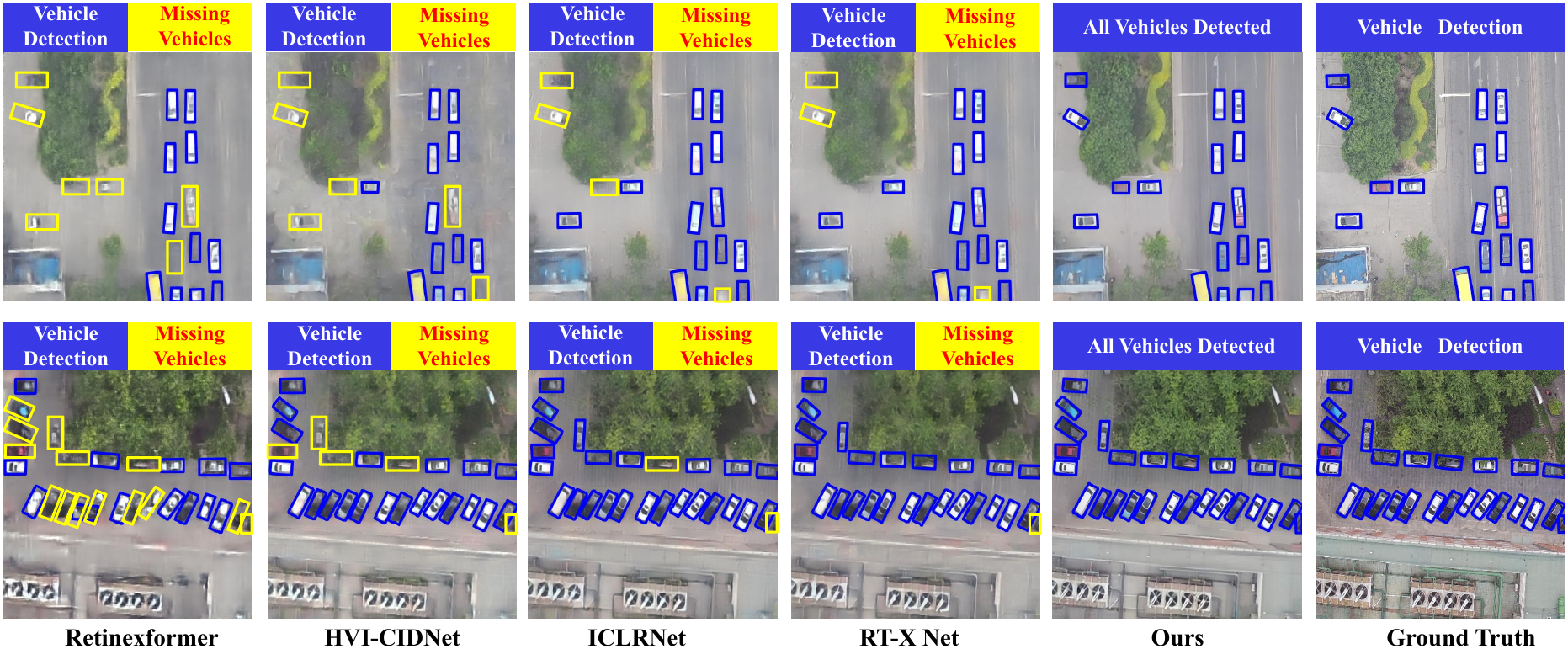}
    \caption{Qualitative comparison of vehicle detection results on DroneVehicle. Blue boxes indicate detected vehicles, while yellow boxes highlight missed vehicles.}
    \label{fig:detection_dronevehicle}
\end{figure}

Figure~\ref{fig:detection_dronevehicle} provides corresponding visual comparisons. Competing methods miss several vehicles near vegetation and within densely parked groups, as highlighted by the yellow boxes. RADNet-enhanced images enable the detector to identify more of these targets in the displayed examples. These observations are consistent with the quantitative improvement in recall.

\subsubsection{Semantic segmentation}

\begin{figure}[!htbp]
\linespread{1}\selectfont
    \centering
    \includegraphics[width=\linewidth]{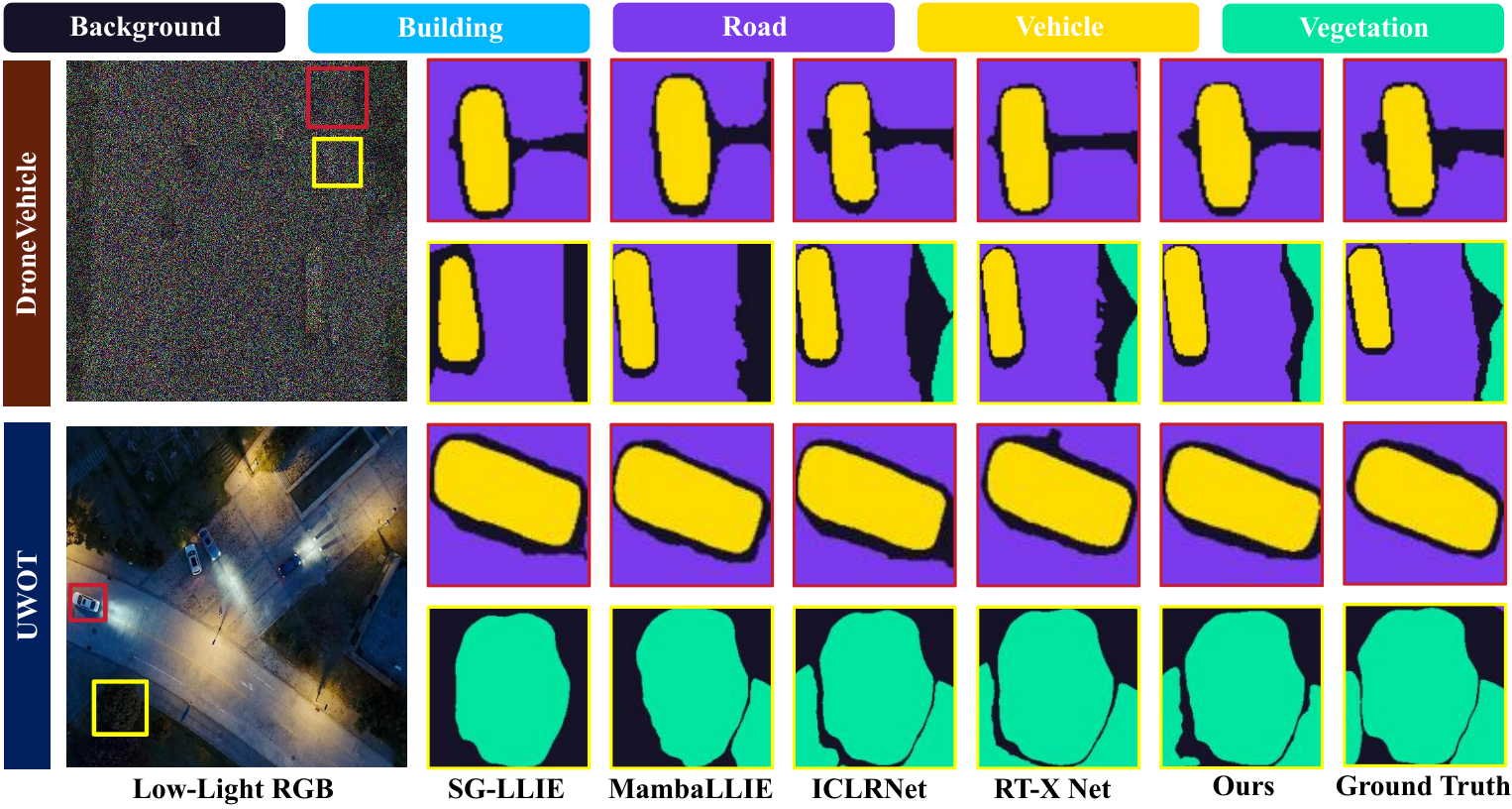}
    \caption{Qualitative comparison of segmentation consistency on DroneVehicle and UWOT. Reference masks are generated by SAM 3 from normal-light images.}
    \label{fig:segmentation_dronevehicle_uwot}
\end{figure}

\textbf{DroneVehicle and UWOT.}
Table~\ref{tab:dronevehicle_uwot_segmentation} shows that RADNet achieves the best segmentation consistency with SAM 3 predictions from normal-light images across all three metrics. Compared with RT-X Net, foreground IoU improves by 7.72 and 4.60 percentage points on DroneVehicle and UWOT, respectively. Figure~\ref{fig:segmentation_dronevehicle_uwot} shows closer agreement in vehicle contours and vegetation regions. These results measure consistency with model-generated references rather than segmentation accuracy against manual annotations.

\begin{table}[!htbp]
\linespread{1}\selectfont
\centering
\caption{Quantitative comparison of segmentation consistency on the DroneVehicle and UWOT datasets using SAM 3 pseudo-labels generated from normal-light images. The best results are highlighted in bold.}
\label{tab:dronevehicle_uwot_segmentation}

\fontsize{10pt}{12pt}\selectfont
\setlength{\tabcolsep}{4pt}

\resizebox{\linewidth}{!}{
\begin{tabular}{lcccccc}
\toprule

\multicolumn{1}{c}{\multirow{2}{*}{\textbf{Method}}}
& \multicolumn{3}{c}{\textbf{DroneVehicle dataset}}
& \multicolumn{3}{c}{\textbf{UWOT dataset}} \\

\cmidrule(lr){2-4}
\cmidrule(lr){5-7}

\multicolumn{1}{c}{}
& \multicolumn{1}{c}{\textbf{mIoU$_{\mathrm{fg}}$ (\%)$\uparrow$}}
& \multicolumn{1}{c}{\textbf{mDice$_{\mathrm{fg}}$ (\%)$\uparrow$}}
& \multicolumn{1}{c}{\textbf{ACC (\%)$\uparrow$}}
& \multicolumn{1}{c}{\textbf{mIoU$_{\mathrm{fg}}$ (\%)$\uparrow$}}
& \multicolumn{1}{c}{\textbf{mDice$_{\mathrm{fg}}$ (\%)$\uparrow$}}
& \multicolumn{1}{c}{\textbf{ACC (\%)$\uparrow$}} \\

\midrule

SG-LLIE
& 48.86 & 61.55 & 75.74
& 68.14 & 78.84 & 87.66 \\

MambaLLIE
& 50.01 & 60.80 & 79.79
& 68.26 & 78.28 & 87.60 \\

ICLRNet
& 52.06 & 63.20 & 82.10
& 69.19 & 79.46 & 88.04 \\

RT-X Net
& 54.19 & 65.22 & 82.12
& 70.19 & 80.35 & 87.67 \\

\textbf{Ours}
& \textbf{61.91}
& \textbf{72.59}
& \textbf{84.54}
& \textbf{74.79}
& \textbf{84.29}
& \textbf{89.51} \\

\bottomrule
\end{tabular}
}
\end{table}

\textbf{KUST4K.}
For KUST4K, we use a fixed SegFormer model and evaluate its predictions against the dataset's segmentation labels. As shown in Table~\ref{tab:kust4k_segmentation}, RADNet achieves 68.01\% mIoU, 75.37\% mDice, and 97.72\% ACC, improving upon RT-X Net by 2.59, 1.85, and 0.62 percentage points, respectively.

\begin{table}[!htbp]
\linespread{1}\selectfont
\centering
\caption{Quantitative comparison of segmentation performance
on the KUST4K dataset. The best results are highlighted in bold.}
\label{tab:kust4k_segmentation}

\fontsize{10pt}{12pt}\selectfont
\setlength{\tabcolsep}{10pt}
\renewcommand{\arraystretch}{1.05}

\begin{tabular}{lccc}
\toprule
\textbf{Method} &
\textbf{mIoU (\%)$\uparrow$} &
\textbf{mDice (\%)$\uparrow$} &
\textbf{ACC (\%)$\uparrow$} \\
\midrule

MambaLLIE & 59.49 & 68.62 & 95.95 \\
DarkIR    & 60.94 & 69.90 & 96.05 \\
ICLRNet   & 62.52 & 71.23 & 96.67 \\
RT-X Net  & 65.42 & 73.52 & 97.10 \\
\textbf{Ours} &
\textbf{68.01} &
\textbf{75.37} &
\textbf{97.72} \\

\bottomrule
\end{tabular}
\end{table}

\begin{figure}[!htbp]
\linespread{1}\selectfont
    \centering
    \includegraphics[width=\linewidth]{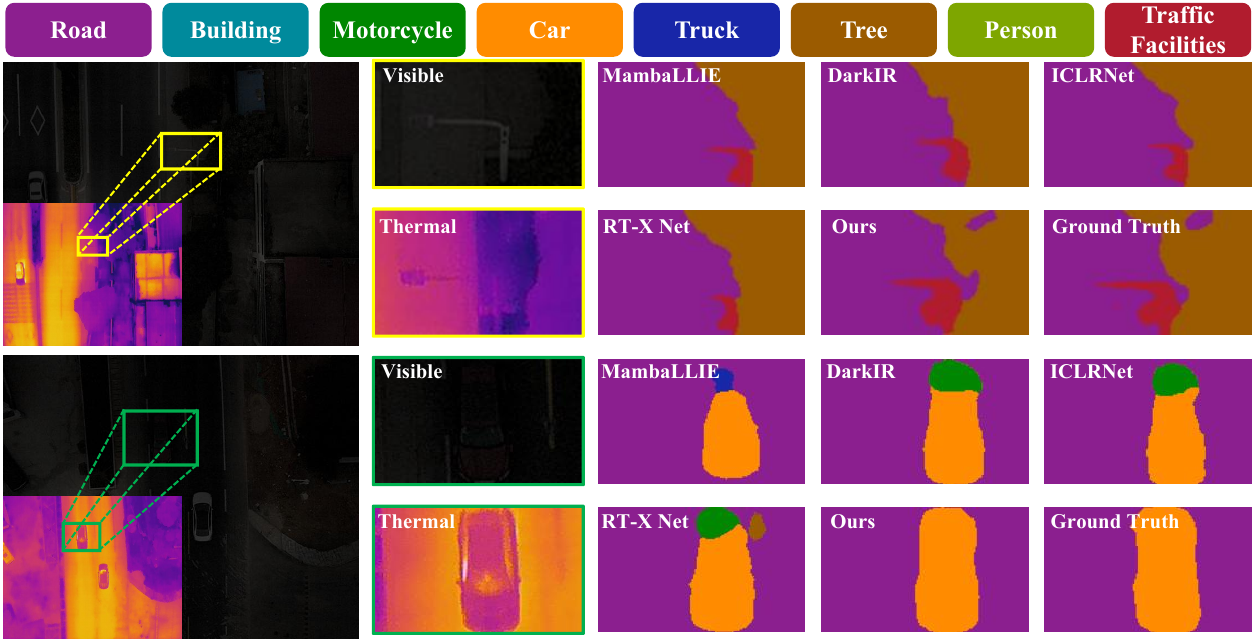}
    \caption{Qualitative comparison of segmentation results on KUST4K using a fixed SegFormer model. Colored boxes indicate the regions shown in the enlarged views.}
    \label{fig:segmentation_kust4k}
\end{figure}

Figure~\ref{fig:segmentation_kust4k} presents representative segmentation results. In the first example, RADNet better preserves the extent and shape of the traffic-facility region. In the second example, several competing results assign part of the car to the motorcycle category, whereas RADNet produces a more complete car region consistent with the dataset annotation. These observations illustrate the benefit of the enhanced images for recovering local semantic structures.

\section{Conclusion}
\label{sec:conclusion}

We presented RADNet, a Retinex-based adaptive spatial diffusion network for thermal-guided low-light UAV image enhancement. RADNet couples demand- and reliability-aware thermal guidance with diffusion-inspired illumination propagation, transforming suitable thermal structures into adaptive diffusion coefficients and boundary responses for Retinex illumination refinement. Experiments on three datasets demonstrate improved reconstruction quality with favorable model complexity, while ablations support both modules. Enhanced images also improve vehicle detection, KUST4K segmentation accuracy, and segmentation consistency with normal-light pseudo-labels on DroneVehicle and UWOT. Fine textures remain difficult to recover under severe degradation. Future work will address stronger misalignment and broader real-world nighttime conditions.
\FloatBarrier

\section*{CRediT authorship contribution statement}

\noindent
\textbf{Yu Wang:} Conceptualization, Methodology, Software, Investigation,
Formal analysis, Visualization, Writing -- original draft.
\textbf{Zhicheng Zhao:} Conceptualization, Investigation,
Supervision, Funding acquisition, Writing -- original draft.
\textbf{Jiangong Xu:} Formal analysis, Methodology, Investigation, Validation,
Writing -- review \& editing.
\textbf{Dong Geng:} Investigation, Data curation, Validation,
Writing -- review \& editing.
\textbf{Changyu Shi:} Investigation, Formal analysis, Validation,
Writing -- review \& editing.
\textbf{Chenglong Li:} Validation,
Supervision, Writing -- review \& editing.
\textbf{Jin Tang:} Supervision, Validation, Writing -- review \& editing.
\textbf{Bin Luo:} Supervision, Validation,
Funding acquisition, Writing -- review \& editing.

\section*{Data availability}

Data will be made available on request.

\section*{Declaration of competing interest}

The authors declare that they have no known competing financial
interests or personal relationships that could have appeared
to influence the work reported in this paper.

\section*{Acknowledgments}
This work was supported by the National Natural Science Foundation of China (Grant Nos. 62306005, 62676001, and 62576006).

\IfFileExists{reference.bib}{%
  \bibliographystyle{elsarticle-num}%
  \bibliography{reference}%
}{%
  \input{references-from-pdf.tex}%
}
\end{document}